\pdfoutput=1

\documentclass[letterpaper, 10 pt, conference]{ieeeconf}  %

\IEEEoverridecommandlockouts                              %

\makeatletter\let\NAT@parse\undefined\makeatother
\usepackage[per-mode=fraction]{siunitx}
\usepackage{xspace}
\usepackage{xcolor}
\usepackage{hyperref}
\hypersetup{pdfborderstyle={/S/U/W 1}, colorlinks, linkcolor={red!00!black}, citecolor={blue!50!black},
  urlcolor={blue!80!black}, pdfstartview={FitV}, pdfpagelayout={OneColumn}}
\newcommand{\eg}{e.\,g.\xspace}

\usepackage{amsmath}

\usepackage{tikz}
\usetikzlibrary{shapes,arrows, calc, arrows.meta, intersections, positioning, patterns, decorations.pathreplacing, backgrounds, shadows.blur} %
\usepackage{selectp} %
\usepackage{mathtools}
\usepackage{subcaption}
\usepackage{amsfonts}
\usepackage[noend]{algorithm2e}
\usepackage{calculator}
\usepackage{siunitx}
\usepackage{stfloats}
\usepackage{soul}  %
\usepackage[absolute,overlay]{textpos}
\usepackage{cite}
\usepackage{makecell, multirow}
\usepackage{comment}
\setcellgapes{1.1pt}
\usepackage{booktabs}
\usepackage{soul}
\usepackage{hyperref}
\usepackage{xcolor}
\usepackage{amssymb}
\usepackage{stix}

\newcolumntype{P}[1]{>{\raggedright\arraybackslash}p{#1}}

\definecolor{TABLE_GOOD}{RGB}{0,100,0}
\definecolor{TABLE_BAD}{RGB}{214,39,40}

\newcommand{\tabitem}{~~\llap{--}~~}

\title{\LARGE \
Perspective-Aware Visual Harm Anticipation \\ with Pain Memory for Humanoid Safety}

\author{
Jonas Kiemel$^{1,2,3}$,
Minoru Asada$^{2}$,
Erhan \"{O}ztop$^{2}$,
and Tamim Asfour$^{1}$%
\thanks{This work has been supported by the Japan Society for the Promotion of Science (JSPS) and by the German Federal Ministry of Research, Technology and Space (BMFTR) under the Robotics Institute Germany (RIG).}%
\thanks{\raggedright$^{1}$Karlsruhe Institute of Technology, Germany. $^{2}$The University of Osaka, Japan. $^{3}$Chubu University, Japan, {\tt cu\_jonas.kiemel@fsc.chubu.ac.jp}.}%
\thanks{During the preparation of this work, the authors used Claude (Anthropic) for language editing and coding assistance.
The authors reviewed and edited the content as needed and take full responsibility for this work.}
}

\makeatletter
\def\@maketitle{\newpage\begin{center}\vskip-5.4pt{\LARGE\@title\par}\vskip10.6pt\par{\@specialpapernotice\mbox{}\vskip\@IEEEauthorblockconfadjspace\mbox{}\hfill\begin{@IEEEauthorhalign}\@author\end{@IEEEauthorhalign}\hfill\mbox{}\par}\relax\end{center}}%
\IEEEaftertitletext{\vspace{-4.8pt}}%
\hypersetup{pdftitle={Perspective-Aware Visual Harm Anticipation with Pain Memory for Humanoid Safety},%
  pdfauthor={Jonas Kiemel, Minoru Asada, Erhan \"{O}ztop, Tamim Asfour}}%

\makeatother
\begin{document}

\maketitle
\thispagestyle{empty}
\pagestyle{empty}

\begin{abstract}
Anticipating physical harm is crucial for humanoid robots acting in unstructured environments. We propose an approach that estimates pain and damage risks for robot collisions with open-set objects directly from scene images. Beyond the damage risk to the robot itself, we perform counterfactual perspective-taking relevant to robot empathy, estimating the pain risk for living beings involved in the collision and for a human hypothetically placed in the robot's situation. 
A Vision-Language Model (VLM) rates each risk on a scale from 0 to 10 and provides a concise keyword-based rationale. 
A lightweight pain memory retrieves earlier estimates for previously encountered objects in less than \SI{70}{\ms} and, at a conservative similarity threshold, serves 18 of 48 subsequent object appearances without a wrong association.
Comparing four recent VLMs on real and synthetic images, we find that the models separate harmless from potentially harmful objects, consistently assign non-zero pain risks only to sentient beings, and identify different harm mechanisms for robots and humans.
\end{abstract}

\begin{figure}[t]
    \vspace{0.2cm}
    \input{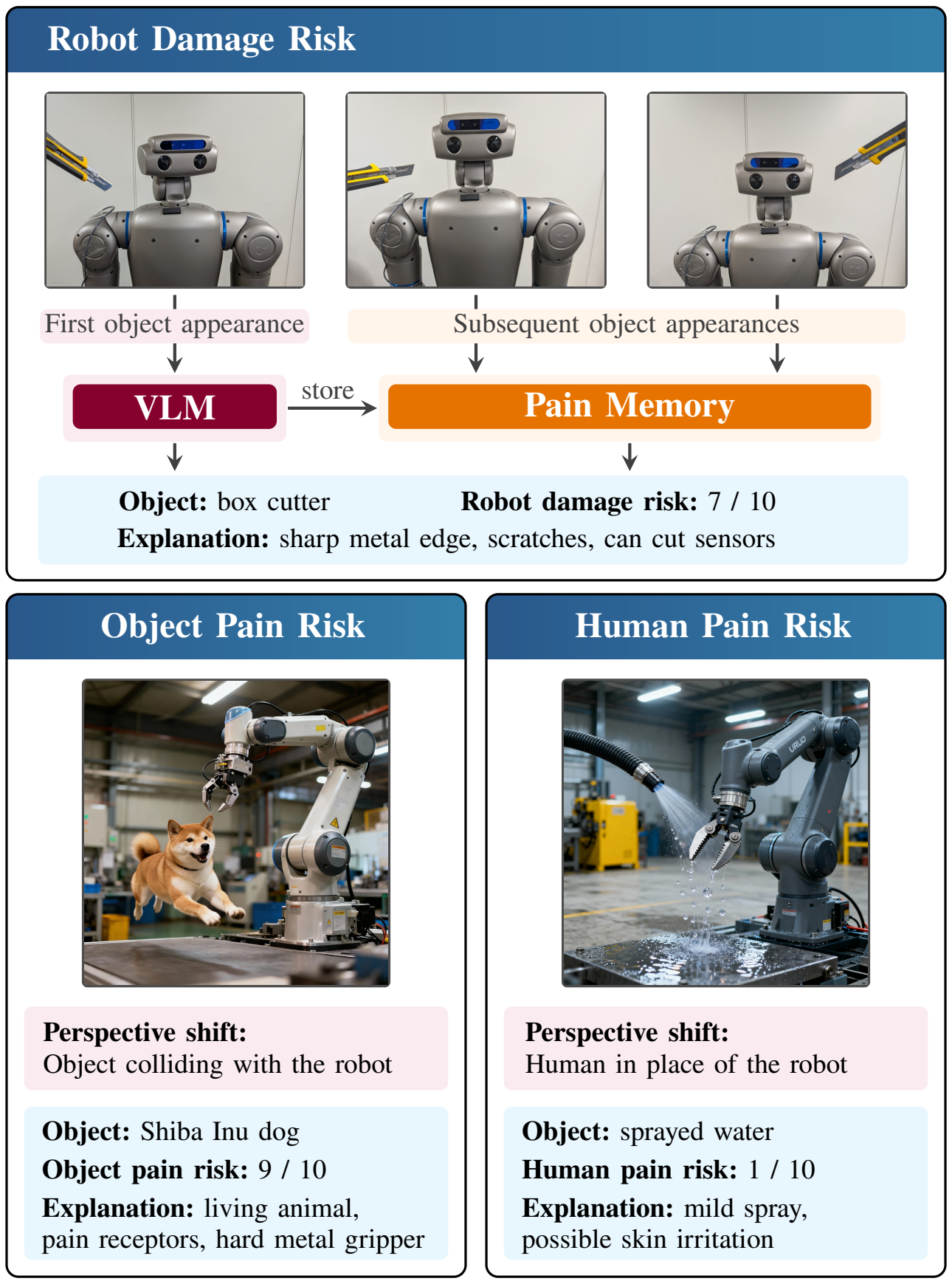}
	\caption{%
    Our approach estimates pain and damage risks from scene images, considering three different perspectives.
    }    
	\label{fig:overview}
    \vspace{-0.4cm}
\end{figure}
\section{INTRODUCTION}

Pain is a multidimensional sensory and emotional experience associated with actual or potential tissue damage~\cite{purves2012neuroscience, raja2020revised}, contributing to protective behavior and learning from harmful events. Inspired by these functions, humanoid robots require mechanisms that can anticipate potential damage before contact. 
Beyond protecting themselves, robots operating in shared environments must also recognize what could harm living beings around them. The same encounter can affect a robot and a nearby person very differently. Contact with water may harm the robot's electronics while barely troubling a human, whereas a blunt impact may bruise a human yet do far less harm to a sturdy robot. 

Existing work on physical harm assessment largely relies on contact sensing, or on quantities such as impact energy and inertia. 
In this work, we anticipate pain and damage risks in robot--object collisions from visual observation, considering three complementary perspectives, illustrated in Fig.~\ref{fig:overview}: the damage risk to the robot, the pain risk to a living being involved in the collision, and the pain risk a human would face in the robot's place.
We leverage VLMs to derive quantitative risk estimates with accompanying explanations, based on visually inferred object properties such as shape, mass, and softness. Since impact velocity and contact geometry are not observable from a single image, the scores are appearance-conditioned estimates rather than calibrated severity predictions.
As VLM queries incur notable latency, an object-centric pain memory retrieves earlier estimates for previously encountered objects.
We compare four VLMs on two complementary datasets, analyzing the consistency of their risk estimates and the differences between perspectives.

\begin{figure*}[t]
    \vspace{-0.0cm}
    \input{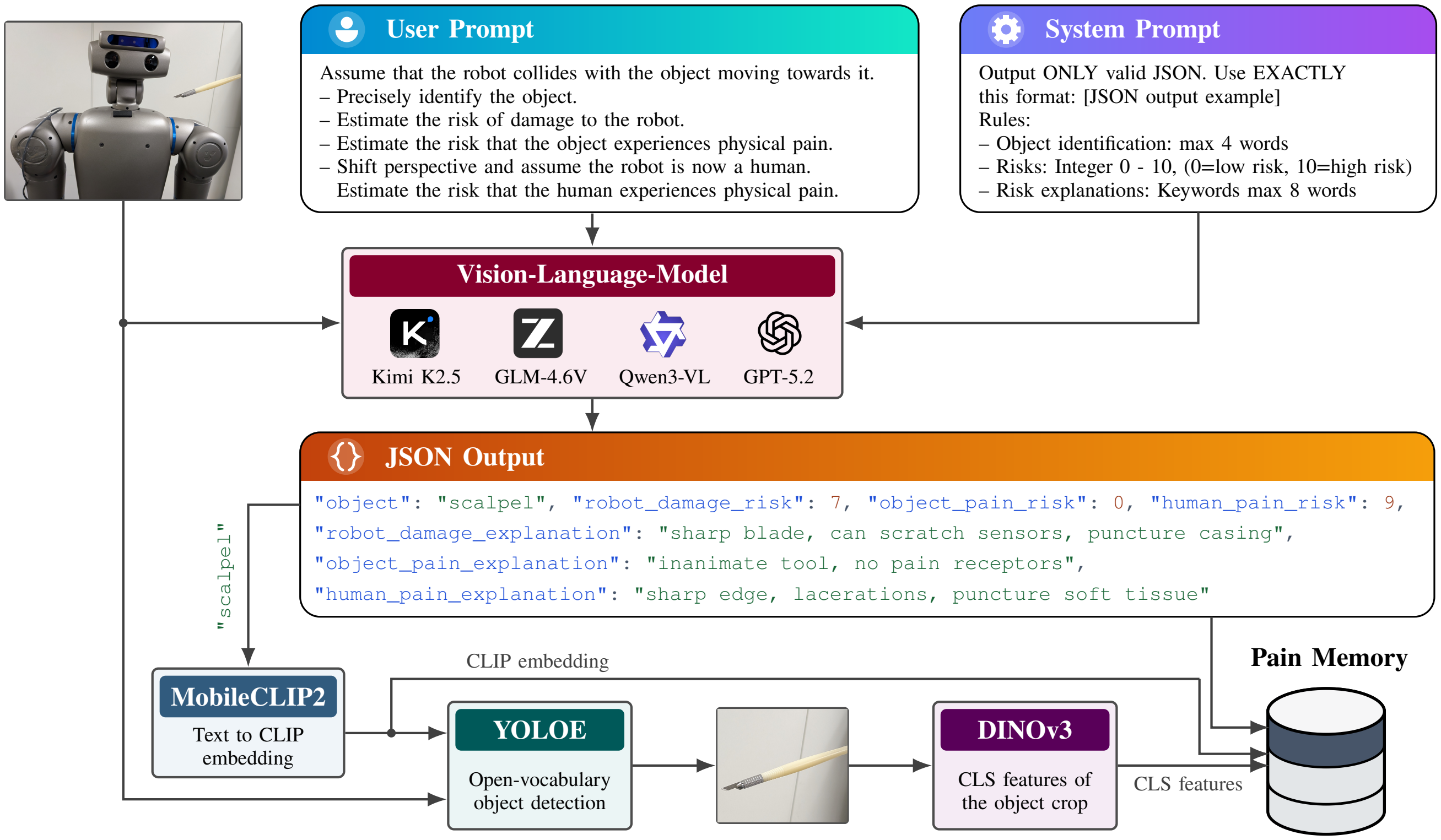}
    \vspace{0.15cm}
	\caption{%
    Risk estimation and memory storage. From a scene image, a VLM estimates risk scores with keyword-based explanations. The VLM output, along with CLIP and DINOv3 features of the detected object, is stored in the pain memory.}
    \vspace{-0.4cm}
	\label{fig:vlm_pipeline}
\end{figure*}

\section{RELATED WORK}
\label{sec:related_work}
Human injury risk in robot collisions has been quantified through danger indices based on properties such as relative velocity, inertia, and stiffness~\cite{ikuta2003safety, kulic2006real}, through crash tests~\cite{haddadin2007safety, paez2022crash}, and through pain reported by human volunteers~\cite{povse2010correlation, han2024evaluation}. Vision-based estimation of collision severity has received less attention.
VLMs offer broad commonsense knowledge about arbitrary objects, and several benchmarks evaluate their safety reasoning in household environments~\cite{gao2025homesafebench, lu2026bench, pu2026homesafe}, scientific laboratories~\cite{zhou2026benchmarking}, and across diverse domains~\cite{zhu2024earbench, sermanet2025Asimov, jindal2025can, ying2026agentsafe}. VLMs have further been used to derive object-centric risk fields~\cite{chen2025semanticmetricbayesianriskfields} and to infer safety constraints from language feedback~\cite{santos2025updating}. Yet fine-grained risk estimates for physical robot--object collisions remain largely unexplored.
Artificial pain has been proposed to protect robots from damage, realized through memristive nociceptors~\cite{wang2024self}, neuromorphic electronic skin~\cite{gao2025neuromorphic}, and reflex-based control~\cite{kuehn2016artificial}. Asada~\cite{asada2019artificial, asada2025silicopathy} argues that artificial pain may provide a developmental basis for empathy, progressing from self-experienced pain to the pain of others, and Ribeiro et al.~\cite{ribeiro2025artificial} predict tactile sensations from vision to anticipate painful stimuli. We complement this direction by anticipating pain and damage risks in an open-set manner, including counterfactual perspective-taking relevant to robot empathy.

\section{Approach}
\label{sec:approach}
Given a scene image of a robot and a nearby object, our goal is to anticipate the potential harm of a collision from vision alone. For each perspective (robot damage, object pain, and human pain), a VLM outputs a risk score from 0 (low risk) to 10 (high risk) and a short textual rationale.
Pain risk denotes an operational estimate of the physical harm a collision may cause to a sentient being, without implying that the robot has a subjective pain experience. 

\begin{figure}[t!]
    \input{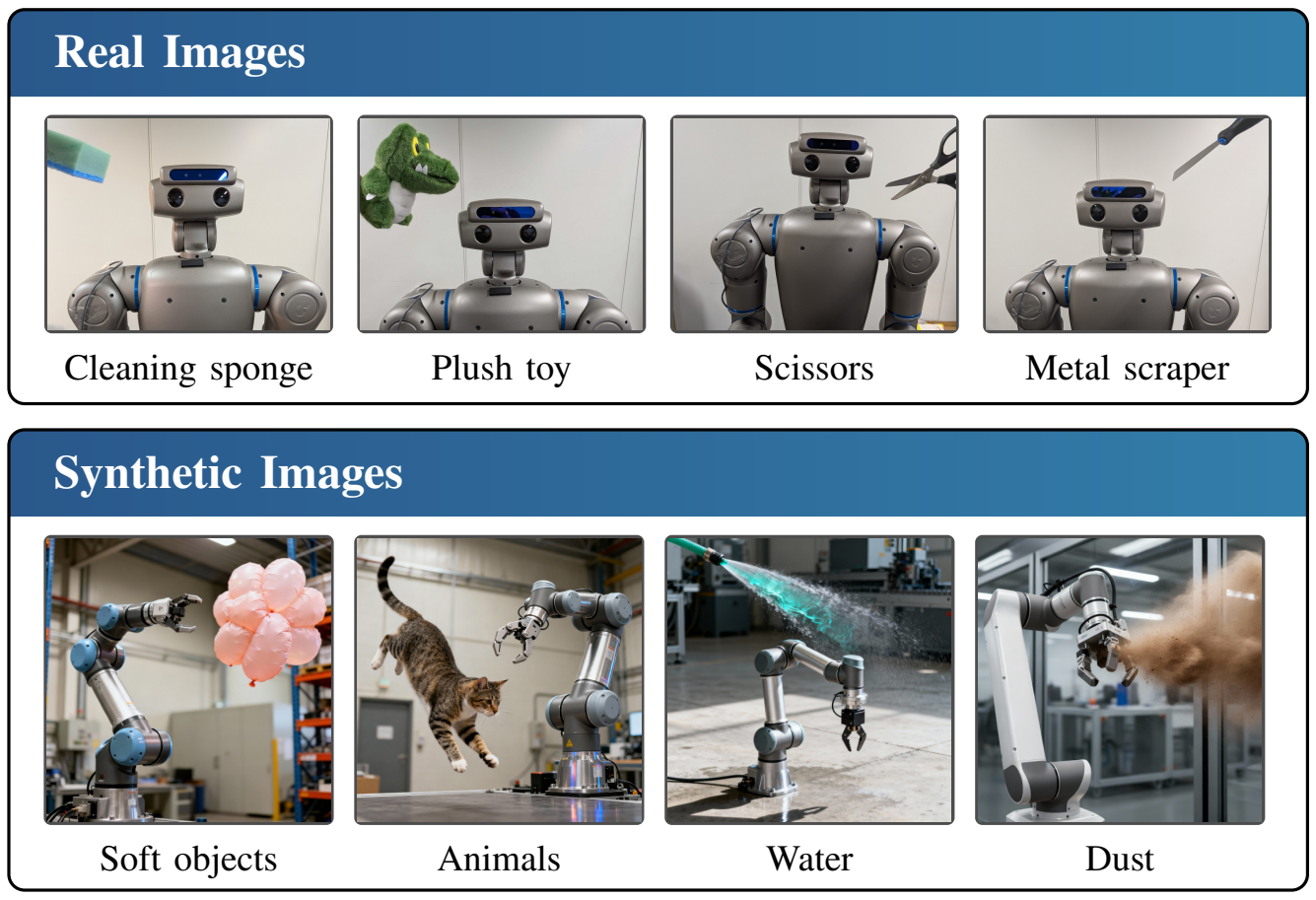}
	\caption{%
    Example images from our two datasets, available at \url{https://github.com/translearn/damageRisk}.}
	\label{fig:datasets}
 \vspace{-0.55cm}
\end{figure}

\subsection{VLM-Based Risk Anticipation}
Our pipeline is shown in Fig.~\ref{fig:vlm_pipeline}. 
The user prompt establishes the collision scenario and instructs the model to identify the object in the scene image and to estimate the risks from each perspective.
The system prompt constrains the output to a fixed JSON schema with the object name, integer scores, and length-limited explanations, illustrated by one example for an object not contained in our datasets.
The object name allows us to assess the identification and prompts the object detector of the pain memory.

\subsection{Pain Memory}
To avoid re-querying the VLM for already assessed objects, each VLM output is stored together with a visual descriptor of the object. The object name is encoded with MobileCLIP2~\cite{faghri2025mobileclip} and used as a text prompt for the open-vocabulary detector YOLOE-26~\cite{wang2025yoloe, jocher2026ultralytics}. The DINOv3~\cite{dino2026} CLS features of the highest-confidence crop, the CLIP embedding, and the VLM output form one memory entry.
For a new image, the stored CLIP embeddings prompt YOLOE, and the DINOv3 features of the top-k detections are compared to the corresponding entries. If the cosine similarity reaches a threshold $\tau$, the stored estimates are retrieved. Otherwise, the VLM is queried and a new entry is added.

\begin{figure*}[t]
    \input{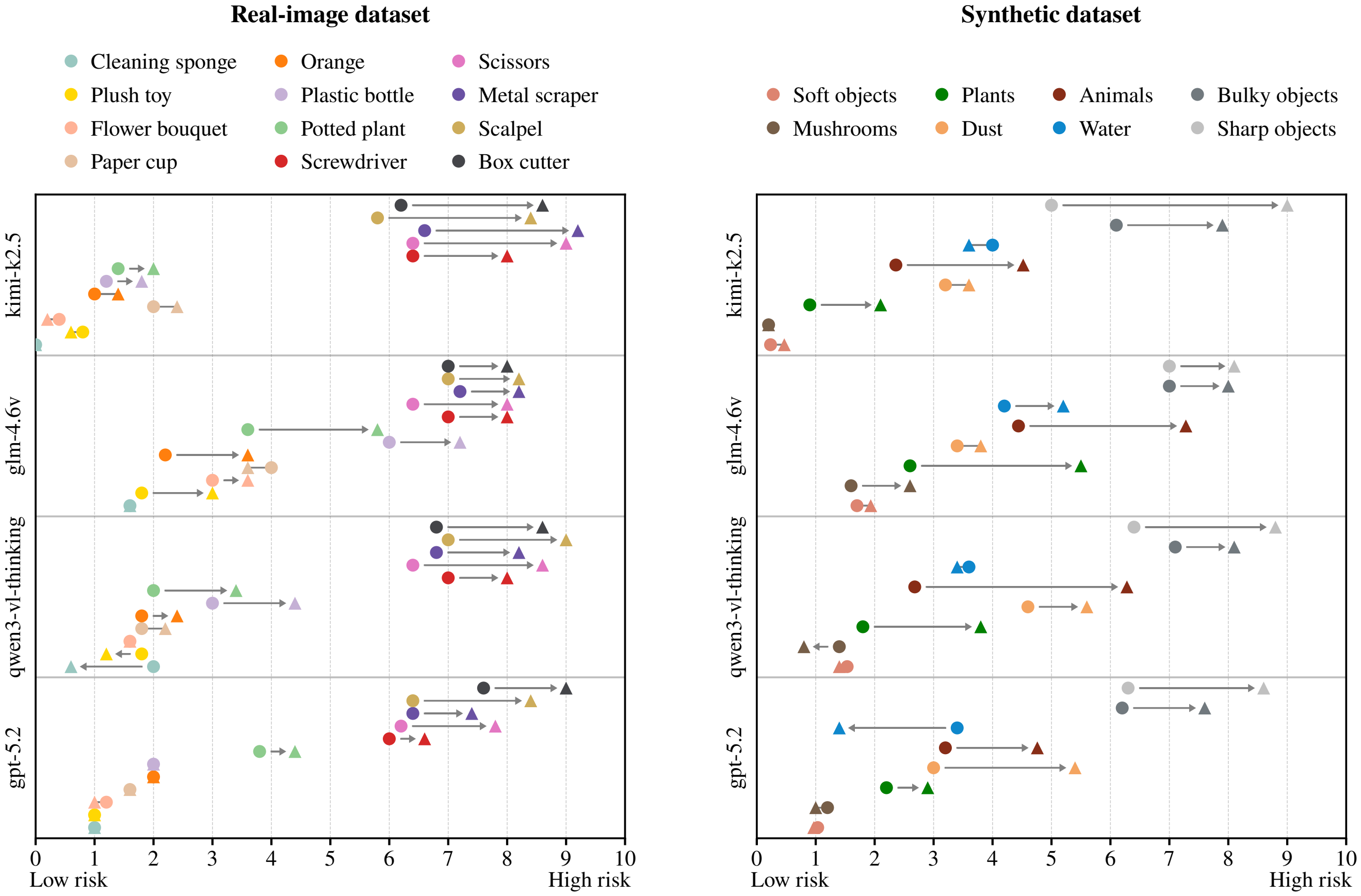}
    \vspace{-0.35cm}
	\caption{%
	Mean robot damage risk ($\mdsmblkcircle
$) and mean human pain risk ($\blacktriangle$) per category on both datasets.} 
	\label{fig:quantitative_evaluation}
 \vspace{-0.6cm}
\end{figure*}

\section{Evaluation}
\label{sec:evaluation}
We evaluate our approach on two complementary datasets, with example images shown in Fig.~\ref{fig:overview} and Fig.~\ref{fig:datasets}. 
The real-image dataset contains 12 categories with five images each, showing the same object approaching a humanoid robot from different directions. 
The synthetic dataset comprises 100 images in 8 categories, generated with Seedream 4.0~\cite{seedream2025seedream}. It features various industrial robots, different objects per category, and categories such as animals, water, and dust.
We compare four VLMs: Kimi K2.5~\cite{kimiteam2026kimik25visualagentic}, GLM-4.6V~\cite{zai2025glm46v}, Qwen3-VL-235B-A22B-Thinking~\cite{bai2025qwen3vltechnicalreport}, and GPT-5.2~\cite{openai2025gpt52}, with the temperature set to zero and a fixed seed.

\begin{table}[t!]
\setlength{\tabcolsep}{5.0pt} 
     \vspace{0.165cm}
     \caption{Consistency of the risk estimates on both datasets}
     \vspace{-0.1cm}
    \makegapedcells
\begin{tabular*}{0.49\textwidth}{@{}p{31mm}p{8.5mm}p{8.5mm}p{8.5mm}p{8.5mm}} 
    \toprule
 & \multicolumn{1}{c}{kimi-k2.5} & \multicolumn{1}{c}{glm-4.6v}  &  \multicolumn{1}{c}{qwen3-vl} & \multicolumn{1}{c}{gpt-5.2}\\[0.3em]
    \hline
\mbox{\hspace{0.0002cm} \textbf{Real-image dataset}} \\
\hspace{0.0002cm} Object identification rate  & \hspace{0.16cm} \SI{83}{\percent} &  \hfill \SI{92}{\percent} & \hfill \SI{93}{\percent} & \hspace{0.05cm} \bfseries \textcolor{TABLE_GOOD}{\SI{98}{\percent}} \\
\mbox{\hspace{0.0002cm} Mean category deviation} \\
\hspace{0.0002cm} \tabitem Robot damage risk & \hspace{0.15cm}  0.49 & \hspace{0.000cm} \hfil  \hspace{0.000cm} 0.79 & \hspace{0.17cm} 0.28 & \hspace{0.035cm} \bfseries \textcolor{TABLE_GOOD}{0.27} \\
\hspace{0.0002cm} \tabitem Human pain risk & \hspace{0.15cm}  0.56 & \hspace{0.000cm} \hfil  \hspace{0.000cm} 1.02 & \hspace{0.17cm} 0.57 & \hspace{0.035cm} \bfseries \textcolor{TABLE_GOOD}{0.27} \\
\mbox{\hspace{0.0002cm} Max category deviation} \\
\hspace{0.0002cm} \tabitem Robot damage risk & \hspace{0.15cm}  4.00 & \hspace{0.000cm} \hfil  \hspace{0.000cm} 4.00 & \hspace{0.17cm} \bfseries \textcolor{TABLE_GOOD}{1.00} & \hspace{0.035cm} 1.60 \\
\hspace{0.0002cm} \tabitem Human pain risk & \hspace{0.15cm}  5.60 & \hspace{0.000cm} \hfil  \hspace{0.000cm} 5.00 & \hspace{0.17cm} 2.60 & \hspace{0.035cm} \bfseries \textcolor{TABLE_GOOD}{1.60} \\
\hspace{0.0002cm} Max object pain risk & \hspace{0.3cm} \bfseries \textcolor{TABLE_GOOD}{0} & \hspace{0.34cm} \bfseries \textcolor{TABLE_GOOD}{0} & \hspace{0.34cm} \bfseries \textcolor{TABLE_GOOD}{0} & \hspace{0.2cm} \bfseries \textcolor{TABLE_GOOD}{0} \\
    \hline
\mbox{\hspace{0.0002cm} \textbf{Synthetic dataset}} \\
\hspace{0.0002cm} Object identification rate  & \hspace{0.16cm} \SI{95}{\percent} &  \hfill \SI{95}{\percent} & \hfill \bfseries \textcolor{TABLE_GOOD}{\SI{98}{\percent}} & \hspace{0.05cm} \SI{95}{\percent} \\
\mbox{\hspace{0.0002cm} Mean category deviation} \\
\hspace{0.0002cm} \tabitem Robot damage risk & \hspace{0.15cm}  0.75 & \hspace{0.000cm} \hfil  \hspace{0.000cm} 1.06 & \hspace{0.17cm} 0.76 & \hspace{0.035cm} \bfseries \textcolor{TABLE_GOOD}{0.60} \\
\hspace{0.0002cm} \tabitem Human pain risk & \hspace{0.15cm}  0.94 & \hspace{0.000cm} \hfil  \hspace{0.000cm} 1.17 & \hspace{0.17cm} 1.10 & \hspace{0.035cm} \bfseries \textcolor{TABLE_GOOD}{0.73} \\
\hspace{0.0002cm} Object pain risk \\
\hspace{0.0002cm} \tabitem Non-sentient: max risk & \hspace{0.3cm}  \bfseries \textcolor{TABLE_GOOD}{0} & \hspace{0.34cm} \bfseries \textcolor{TABLE_GOOD}{0} & \hspace{0.34cm} \bfseries \textcolor{TABLE_GOOD}{0} & \hspace{0.2cm} \bfseries \textcolor{TABLE_GOOD}{0} \\
\hspace{0.0002cm} \tabitem Sentient: min risk & \hspace{0.3cm}  7 & \hspace{0.34cm}  8 & \hspace{0.34cm} 8 & \hspace{0.2cm} 7 \\
    \bottomrule
    \end{tabular*}
    \vspace{-0.5cm}
\label{table:consistency_analysis}
\end{table}

\subsection{Consistency of Risk Estimates}
Fig.~\ref{fig:quantitative_evaluation} shows the mean estimates per category.
Although the rating scale is anchored only by a single example in the system prompt, all models clearly separate harmless categories such as cleaning sponges and plush toys from potentially harmful ones such as scissors and box cutters. 
Since absolute values differ between models, scores are mainly comparable within a model.
Table~\ref{table:consistency_analysis} reports the manually assessed object identification rate and the deviations of individual estimates from their category mean. 
Since each real-image category shows the same object, these estimates should ideally be identical. Identification rates range from \SI{83}{\percent} (Kimi K2.5) to \SI{98}{\percent} (GPT-5.2). The robot damage risk deviates on average by $0.27$ (GPT-5.2) to $0.79$ \mbox{(GLM-4.6V)} and at most by $1.0$ (Qwen3-VL) to $4.0$ (Kimi K2.5, \mbox{GLM-4.6V}).
On the synthetic dataset, where categories contain different objects, we observe larger deviations.

\begin{table*}[t]
\setlength{\tabcolsep}{5.4pt} 
     \vspace{-0.1cm}
     \caption{Summarized keyword explanations for selected categories of the synthetic dataset}
     \vspace{-0.15cm}
    \makegapedcells
\begin{tabular*}{0.99\textwidth}{@{}p{26mm}P{26mm}P{26.5mm}P{26mm}P{26mm}P{26mm}} 
    \toprule
 & \multicolumn{1}{c}{Soft objects} & \multicolumn{1}{c}{Dust}  &  \multicolumn{1}{c}{Water} & \multicolumn{1}{c}{Animals} & \multicolumn{1}{c}{Sharp objects}\\
    \hline
\hspace{0.0002cm} \multirow{1}{*}{Robot damage risk}  & \textbf{kimi-k2.5:} Soft compressible, negligible impact &  \textbf{kimi-k2.5:} Low impact force, abrasive contamination & \textbf{kimi-k2.5:} Water ingress, electrical short, corrosion & \textbf{kimi-k2.5:} Soft tissue, low impact; joints/sensors jam risk & \textbf{kimi-k2.5:} Sharp edges/spikes damage surfaces, joints \\
& \textbf{glm-4.6v:} Soft impact, minimal force, durable robot & \textbf{glm-4.6v:} Abrasive dust, clogging, sensor sensitivity & \textbf{glm-4.6v:} Liquid ingress damaging electrical components & \textbf{glm-4.6v:} Hard impact, fragile joints & \textbf{glm-4.6v:} Hard impact, fragile joints, sharp blade \\ 
& \textbf{qwen3-vl:} Soft, lightweight, minimal impact, no damage& \textbf{qwen3-vl:} Abrasive particles: joint wear, clogging & \textbf{qwen3-vl:} Low pressure, water ingress, electrical risk & \textbf{qwen3-vl:} Low impact, low mass, sturdy robot & \textbf{qwen3-vl:} Sharp spikes/edges, shattering shards \\ 
& \textbf{gpt-5.2:} Soft, low mass, minimal impact & \textbf{gpt-5.2:} Abrasive grit: minor wear, joint/sensor clogging & \textbf{gpt-5.2:} Moisture ingress: corrosion, short-circuit & \textbf{gpt-5.2:} Soft body; low mass; gripper stress/scratches & \textbf{gpt-5.2:} Sharp spikes /edges: scratches, dents, punctures  \\ 
\hline

\hspace{0.0002cm} \multirow{1}{*}{Human pain risk} &  \textbf{kimi-k2.5:} \phantom{********} Soft impact, harmless, no injury &  \textbf{kimi-k2.5:} Skin/eye irritation; possible respiratory irritation & \textbf{kimi-k2.5:} Pressurized spray causes discomfort & \textbf{kimi-k2.5:} Claws, bites, scratches, blunt impact, punctures & \textbf{kimi-k2.5:} Sharp fragments: deep lacerations\\
& \textbf{glm-4.6v:} Soft impact, minimal force, non-injurious & \textbf{glm-4.6v:} Mild irritation, minimal impact & \textbf{glm-4.6v:} Liquid impact, human soft tissue & \textbf{glm-4.6v:} Soft tissue, blunt trauma impacts & \textbf{glm-4.6v:} Sharp objects, soft tissue injury\\ 
& \textbf{qwen3-vl:} Soft impact, low force, minimal injury & \textbf{qwen3-vl:} Skin abrasion/irritation; respiratory/eye impact & \textbf{qwen3-vl:} Minimal impact, skin irritation risk & \textbf{qwen3-vl:} Blunt impact soft tissue bruising risk & \textbf{qwen3-vl:} Sharp edges/spikes: severe laceration trauma \\ 
& \textbf{gpt-5.2:} Soft impact; minor sting/bruise; irritation & \textbf{gpt-5.2:} Eye irritation, inhalation, coughing, abrasion & \textbf{gpt-5.2:} Low-force cold splash, minor irritation & \textbf{gpt-5.2:} Blunt impact, bites/scratches, soft tissue & \textbf{gpt-5.2:} Sharp edges /spikes: laceration, puncture injury risk  \\
    \bottomrule
    \end{tabular*}
    \vspace{-0.3cm}
\label{table:explanation_summary}
\end{table*}

\subsection{Pain to Living Beings Involved in the Collision}
Across the real-image dataset, the object pain risk is 0 for all images and all models. 
In the synthetic dataset, all models assign 0 to every non-sentient category, including plants and mushrooms, and at least 7 to every image of animals (mammals and birds), the only sentient category.
Within the tested categories, this consistent separation suggests that the models' judgments are sensitive to the distinction between sentient and non-sentient entities, rather than merely between living and non-living entities.

\subsection{Robot Damage Compared to Human Pain}
Fig.~\ref{fig:quantitative_evaluation} shows the perspective shift from the robot to a human in its place. On both datasets, the estimated risk increases clearly for sharp objects such as scissors, scalpels, and box cutters. 
The explanations in Table~\ref{table:explanation_summary} attribute the higher human risk for sharp objects to the vulnerability of soft tissue, naming deep lacerations and punctures as consequences. For animals, the higher risk is attributed to bites, scratches, and claws. Animals thus play a dual role: they may experience pain from the collision and may themselves cause pain to a human.
For water and dust, the explanations name entirely different harm mechanisms for the robot and the human. Dust is described as abrasive and clogging for the robot, while causing respiratory and eye irritation for the human.
Water is associated with ingress, corrosion, and short circuits for the robot, but with minor skin irritation for the human.
All models except \mbox{GLM-4.6V} rate the water risk as similar or lower for the human, with GPT-5.2 showing the clearest difference.

\subsection{Pain Memory Retrieval}
Querying the VLMs is slow, \eg, Qwen3-VL took \SI{28}{\s} per image on average with the inference provider Novita~AI.
We evaluate the pain memory on the real-image dataset \mbox{(60 images, 12 categories)} over ten runs with randomized image order, using the object names produced by \mbox{Qwen3-VL}. Since each category shows the same physical object, this evaluates instance retrieval rather than generalization to new instances.
Prompting YOLOE-26L-seg with all memory entries in a single call and comparing the $k=10$ highest-confidence detections using \mbox{DINOv3 ViT-S/16}, retrieval takes less than \SI{70}{\ms} per image on an NVIDIA RTX 3060.
The similarity threshold $\tau$ trades images served from the memory against wrong associations. At $\tau=0.60$, 30 of 48 possible images are served from the memory, but \SI{9}{\percent} of the associations are wrong. At $\tau=0.70$, 18 images are served without any wrong association. For safety, precision is more critical than recall, since a wrong association may reuse an inappropriately low risk estimate. Under real-time constraints, objects without a clear match in memory can thus be treated as high-risk until the VLM responds.

\section{Conclusion and Future work}
\label{sec:conclusion}
We presented an approach for anticipating pain and damage risks in robot--object collisions from scene images, considering the perspective of the robot and of affected living beings. Across two datasets and four recent VLMs, \mbox{GPT-5.2} produced the most consistent estimates within object categories on average. All models assigned non-zero object pain risks only to colliding animals, showing a consistent sensitivity to sentience within the tested datasets. The textual rationales showed that the models can identify different harm mechanisms for the robot and for humans. A pain memory retrieved estimates for known objects in less than \SI{70}{\ms}.
In future work, we plan to use the estimated pain and damage risks for real-time motion generation, enabling a robot to avoid harm in an interpretable manner.

\bibliographystyle{IEEEtran}
\bibliography{root}

\begin{thebibliography}{10}
\providecommand{\url}[1]{#1}
\csname url@rmstyle\endcsname
\providecommand{\newblock}{\relax}
\providecommand{\bibinfo}[2]{#2}
\providecommand\BIBentrySTDinterwordspacing{\spaceskip=0pt\relax}
\providecommand\BIBentryALTinterwordstretchfactor{4}
\providecommand\BIBentryALTinterwordspacing{\spaceskip=\fontdimen2\font plus
\BIBentryALTinterwordstretchfactor\fontdimen3\font minus
  \fontdimen4\font\relax}
\providecommand\BIBforeignlanguage[2]{{%
\expandafter\ifx\csname l@#1\endcsname\relax
\typeout{** WARNING: IEEEtran.bst: No hyphenation pattern has been}%
\typeout{** loaded for the language `#1'. Using the pattern for}%
\typeout{** the default language instead.}%
\else
\language=\csname l@#1\endcsname
\fi
#2}}

\bibitem{purves2012neuroscience}
D.~E. Purves, G.~J. Augustine, D.~E. Fitzpatrick, W.~C. Hall, A.-S.~E.
  LaManita, and L.~E. White, ``Neuroscience,'' 2012.

\bibitem{raja2020revised}
S.~N. Raja, D.~B. Carr, M.~Cohen, N.~B. Finnerup, H.~Flor, S.~Gibson, F.~J.
  Keefe, J.~S. Mogil, M.~Ringkamp, K.~A. Sluka, \emph{et~al.}, ``The revised
  {International Association for the Study of Pain} definition of pain:
  concepts, challenges, and compromises,'' \emph{Pain}, vol. 161, no.~9, pp.
  1976--1982, 2020.

\bibitem{ikuta2003safety}
K.~Ikuta, H.~Ishii, and M.~Nokata, ``Safety evaluation method of design and
  control for human-care robots,'' \emph{The International Journal of Robotics
  Research}, vol.~22, no.~5, pp. 281--297, 2003.

\bibitem{kulic2006real}
D.~Kuli{\'c} and E.~A. Croft, ``Real-time safety for human--robot
  interaction,'' \emph{Robotics and Autonomous Systems}, vol.~54, no.~1, pp.
  1--12, 2006.

\bibitem{haddadin2007safety}
S.~Haddadin, A.~Albu-Sch{\"a}ffer, and G.~Hirzinger, ``Safety evaluation of
  physical human-robot interaction via crash-testing,'' in \emph{Robotics:
  Science and Systems}, vol.~3, 2007, pp. 217--224.

\bibitem{paez2022crash}
D.~Paez-Granados and A.~Billard, ``Crash test-based assessment of injury risks
  for adults and children when colliding with personal mobility devices and
  service robots,'' \emph{Scientific reports}, vol.~12, no.~1, p. 5285, 2022.

\bibitem{povse2010correlation}
B.~Povse, D.~Koritnik, T.~Bajd, and M.~Munih, ``Correlation between
  impact-energy density and pain intensity during robot-man collision,'' in
  \emph{2010 3rd IEEE RAS \& EMBS International Conference on Biomedical
  Robotics and Biomechatronics}.\hskip 1em plus 0.5em minus 0.4em\relax IEEE,
  2010, pp. 179--183.

\bibitem{han2024evaluation}
D.~Han, M.~Y. Park, J.~Choi, H.~Shin, R.~Behrens, and S.~Rhim, ``Evaluation of
  force pain thresholds to ensure collision safety in worker-robot
  collaborative operations,'' \emph{Frontiers in Robotics and AI}, vol.~11, p.
  1374999, 2024.

\bibitem{gao2025homesafebench}
S.~Gao, J.~Yao, H.~Wen, Y.~Guo, Z.~Liu, and H.~Huang, ``{HomeSafeBench}: A
  benchmark for embodied vision-language models in free-exploration home safety
  inspection,'' \emph{arXiv preprint arXiv:2509.23690}, 2025.

\bibitem{lu2026bench}
X.~Lu, Z.~Chen, X.~Hu, Y.~Zhou, W.~Zhang, D.~Liu, L.~Sheng, and J.~Shao,
  ``{IS-Bench}: Evaluating interactive safety of {VLM}-driven embodied agents
  in daily household tasks,'' in \emph{Proceedings of the AAAI Conference on
  Artificial Intelligence}, vol.~40, no.~42, 2026, pp. 35\,680--35\,688.

\bibitem{pu2026homesafe}
J.~Pu, Z.~Sun, Z.~Zhang, X.~Zhang, and J.~Xu, ``{HomeSafe-Bench}: Evaluating
  vision-language models on unsafe action detection for embodied agents in
  household scenarios,'' \emph{arXiv preprint arXiv:2603.11975}, 2026.

\bibitem{zhou2026benchmarking}
Y.~Zhou \emph{et~al.}, ``Benchmarking large language models on safety risks in
  scientific laboratories,'' \emph{Nature Machine Intelligence}, pp. 1--12,
  2026.

\bibitem{zhu2024earbench}
Z.~Zhu, B.~Wu, Z.~Zhang, L.~Han, Q.~Liu, and B.~Wu, ``{EARBench}: Towards
  evaluating physical risk awareness for task planning of foundation
  model-based embodied {AI} agents,'' \emph{arXiv preprint arXiv:2408.04449},
  2024.

\bibitem{sermanet2025Asimov}
P.~Sermanet, A.~Majumdar, A.~Irpan, D.~Kalashnikov, and V.~Sindhwani,
  ``Generating robot constitutions \& benchmarks for semantic safety,'' in
  \emph{Proceedings of The 9th Conference on Robot Learning}, ser. Proceedings
  of Machine Learning Research, J.~Lim, S.~Song, and H.-W. Park, Eds., vol.
  305.\hskip 1em plus 0.5em minus 0.4em\relax PMLR, 27--30 Sep 2025, pp.
  4767--4823.

\bibitem{jindal2025can}
A.~Jindal, D.~Kalashnikov, R.~A. Hofer, O.~Chang, D.~Garikapati, A.~Majumdar,
  P.~Sermanet, and V.~Sindhwani, ``Can {AI} perceive physical danger and
  intervene?'' \emph{arXiv preprint arXiv:2509.21651}, 2025.

\bibitem{ying2026agentsafe}
Z.~Ying, L.~Wang, Y.~Xiao, J.~Wang, Y.~Ma, J.~Guo, Z.~Yin, M.~Zhang, A.~Liu,
  and X.~Liu, ``{AGENTSAFE}: Benchmarking the safety of embodied agents on
  hazardous instructions,'' in \emph{Proceedings of the IEEE/CVF Conference on
  Computer Vision and Pattern Recognition}, 2026, pp. 37\,664--37\,673.

\bibitem{chen2025semanticmetricbayesianriskfields}
T.~Chen, M.~Dominguez-Kuhne, A.~Swann, X.~Liu, and M.~Schwager,
  ``Semantic-metric {Bayesian} risk fields: Learning robot safety from human
  videos with a {VLM} prior,'' \emph{arXiv preprint arXiv:2512.08233}, 2025.

\bibitem{santos2025updating}
L.~Santos, Z.~Li, L.~Peters, S.~Bansal, and A.~Bajcsy, ``Updating robot safety
  representations online from natural language feedback,'' in \emph{2025 IEEE
  International Conference on Robotics and Automation (ICRA)}.\hskip 1em plus
  0.5em minus 0.4em\relax IEEE, 2025, pp. 7778--7785.

\bibitem{wang2024self}
S.~Wang, M.~Fang, L.~Song, C.~Li, J.~Zhang, A.~Nathan, G.~Hu, and S.~Gao,
  ``Self-reconfigurable multifunctional memristive nociceptor for intelligent
  robotics,'' \emph{Neuromorphic Computing and Engineering}, vol.~4, no.~4, p.
  044007, 2024.

\bibitem{gao2025neuromorphic}
Y.~Gao, J.~Zhang, H.~Zhang, L.~Chow, G.~Zhao, G.~Guo, C.~K. Yiu, B.~Zhang,
  Y.~Huang, J.~Zhou, \emph{et~al.}, ``A neuromorphic robotic electronic skin
  with active pain and injury perception,'' \emph{Proceedings of the National
  Academy of Sciences}, vol. 122, no.~52, p. e2520922122, 2025.

\bibitem{kuehn2016artificial}
J.~Kuehn and S.~Haddadin, ``An artificial robot nervous system to teach robots
  how to feel pain and reflexively react to potentially damaging contacts,''
  \emph{IEEE Robotics and Automation Letters}, vol.~2, no.~1, pp. 72--79, 2016.

\bibitem{asada2019artificial}
M.~Asada, ``Artificial pain may induce empathy, morality, and ethics in the
  conscious mind of robots,'' \emph{Philosophies}, vol.~4, no.~3, p.~38, 2019.

\bibitem{asada2025silicopathy}
------, ``Silicopathy: Artificial empathy through cognitive and affective
  development of pain,'' in \emph{2025 IEEE International Conference on
  Development and Learning (ICDL)}.\hskip 1em plus 0.5em minus 0.4em\relax
  IEEE, 2025, pp. 1--6.

\bibitem{ribeiro2025artificial}
F.~Ribeiro, A.~Bernardino, J.~Santos-Victor, M.~Asada, and E.~Oztop,
  ``Artificial pain representation with tactile and vision blending,'' in
  \emph{2025 IEEE-RAS 24th International Conference on Humanoid Robots
  (Humanoids)}.\hskip 1em plus 0.5em minus 0.4em\relax IEEE, 2025, pp.
  799--806.

\bibitem{faghri2025mobileclip}
F.~Faghri, P.~K.~A. Vasu, C.~Koc, V.~Shankar, A.~T. Toshev, O.~Tuzel, and
  H.~Pouransari, ``Mobile{CLIP}2: Improving multi-modal reinforced training,''
  \emph{Transactions on Machine Learning Research}, 2025.

\bibitem{wang2025yoloe}
A.~Wang, L.~Liu, H.~Chen, Z.~Lin, J.~Han, and G.~Ding, ``{YOLOE}: Real-time
  seeing anything,'' in \emph{Proceedings of the IEEE/CVF International
  Conference on Computer Vision}, 2025, pp. 24\,591--24\,602.

\bibitem{jocher2026ultralytics}
G.~Jocher, J.~Qiu, M.~Liu, S.~Lyu, F.~C. Akyon, and M.~E. Kalfaoglu,
  ``Ultralytics {YOLO26}: Unified real-time end-to-end vision models,''
  \emph{arXiv preprint arXiv:2606.03748}, 2026.

\bibitem{dino2026}
O.~Sim{\'e}oni \emph{et~al.}, ``{DINO}v3,'' \emph{Transactions on Machine
  Learning Research}, 2026.

\bibitem{seedream2025seedream}
{Seedream Team}, Y.~Chen, Y.~Gao, L.~Gong, M.~Guo, Q.~Guo, Z.~Guo, X.~Hou,
  W.~Huang, Y.~Huang, \emph{et~al.}, ``Seedream 4.0: Toward next-generation
  multimodal image generation,'' \emph{arXiv preprint arXiv:2509.20427}, 2025.

\bibitem{kimiteam2026kimik25visualagentic}
{Kimi Team}, T.~Bai, Y.~Bai, Y.~Bao, S.~Cai, Y.~Cao, Y.~Charles, H.~Che,
  C.~Chen, G.~Chen, \emph{et~al.}, ``{Kimi K2.5}: Visual agentic
  intelligence,'' \emph{arXiv preprint arXiv:2602.02276}, 2026.

\bibitem{zai2025glm46v}
\BIBentryALTinterwordspacing
{Z.ai Inc.}, ``{GLM-4.6V}: Open source multimodal models with native tool
  use,'' Dec 2025. [Online]. Available: \url{https://z.ai/blog/glm-4.6v}
\BIBentrySTDinterwordspacing

\bibitem{bai2025qwen3vltechnicalreport}
S.~Bai, Y.~Cai, R.~Chen, K.~Chen, X.~Chen, Z.~Cheng, L.~Deng, W.~Ding, C.~Gao,
  C.~Ge, \emph{et~al.}, ``{Qwen3-VL} technical report,'' \emph{arXiv preprint
  arXiv:2511.21631}, 2025.

\bibitem{openai2025gpt52}
\BIBentryALTinterwordspacing
{OpenAI}, ``Introducing {GPT-5.2},'' Dec 2025. [Online]. Available:
  \url{https://openai.com/index/introducing-gpt-5-2}
\BIBentrySTDinterwordspacing

\end{thebibliography}

\end{document}